\RequirePackage{fix-cm}
\documentclass[11pt,onecolumn]{sjtu_sai}
\usepackage{amsmath,amssymb}
\usepackage{pifont}
\usepackage{tabularx}
\usepackage{flafter}
\usepackage{needspace,wrapfig}
\usepackage{xurl}
\usepackage{bookmark}
\usepackage{titletoc}
\setcitestyle{numbers,square,comma}

\newcommand{\usTableHead}[1]{{\sffamily\bfseries\fontsize{7.2}{8.3}\selectfont\boldmath #1}}
\newsavebox{\usHeadCell}
\newsavebox{\usHeadText}
\newcommand{\usFixedHead}[2][c]{%
  \sbox{\usHeadCell}{#2}%
  \sbox{\usHeadText}{\usTableHead{#2}}%
  \raisebox{0pt}[\ht\usHeadCell][\dp\usHeadCell]{%
    \ifdim\wd\usHeadText>\wd\usHeadCell
      \resizebox{\wd\usHeadCell}{\height}{\usebox{\usHeadText}}%
    \else
      \makebox[\wd\usHeadCell][#1]{\usebox{\usHeadText}}%
    \fi}}

\newcommand{\papertitle}{One Action Protocol for All Robots}
\title{\papertitle}
\author[1,2,4]{Fengxiaoxiao Li}
\author[2,\ddagger]{Chao Liang}
\author[2]{Xu Huang}
\author[2]{Yufeng Sun}
\author[2]{Ke Chen}
\author[1,2]{Jianhuan Lai}
\author[2]{Tianyi Ding}
\author[3]{Jiawen Chen}
\author[1,\dagger]{Zhipeng Zhang}
\renewcommand{\affiliationlist}{%
  \affiliationformat[1]{AutoLab, School of Artificial Intelligence, Shanghai Jiao Tong University}\\[2pt]
  \affiliationformat[2]{Research Lab, Anyverse Dynamics}\\[2pt]
  \affiliationformat[3]{Baidu AI Cloud}\\[2pt]
  \affiliationformat[4]{National University of Singapore}%
}
\contribution[\ddagger]{Project leader}
\contribution[\dagger]{Corresponding author}
\hypersetup{
  pdfauthor={Fengxiaoxiao Li, Chao Liang, Xu Huang, Yufeng Sun, Ke Chen, Jianhuan Lai, Tianyi Ding, Jiawen Chen, Zhipeng Zhang},
  pdftitle={\papertitle}
}

\abstract{Scaling embodied intelligence requires not only stronger foundation-model agents (System2) and policies (System1), but also a shared physical execution layer (\emph{System0}) that generalizes across robots and evolves independently. Today, demonstrations and policies remain coupled to robot-specific action spaces and controllers, forcing costly per-robot adaptation and preventing control advances from benefiting existing upstream models. We present \emph{Unified-System0} (US0), a runtime framework that decouples upstream action intent from hardware actuation via an extensible \emph{111D Action Interface}. This protocol unifies base motion, body and foot increments, 22-DoF canonical hand shapes, and gripper openings under shared physical conventions, while each robot's System0 maps targets to native commands via bounded whole-body optimization, geometric hand retargeting, and substep feedback. Across arms, multifingered hands, mobile manipulators, quadrupeds, and humanoids in simulation and on hardware, one protocol executes multi-robot teleoperation, egocentric human-to-hardware transfer, cross-hand manipulation, and agile maneuvers from triple jumps to inversions. Holding upstream models fixed, US0 transfers frozen System1 policies zero-shot to three heterogeneous target embodiments on each of two benchmarks, achieving 57.92\% mean success on 50 RoboTwin tasks after transfer from ALOHA-AgileX and 36.67\% mean skill completion on 10 more demanding whole-body mobile manipulation tasks in BEHAVIOR-1K after transfer from R1 Pro, and supports closed-loop System2 agents across four mobile manipulators. Conversely, upgrading System0 under fixed 111D commands lifts mobile manipulation success on 100 tasks from 38\% to 44\% by combining steering feedback with collision avoidance and doubles dynamic quadruped pass rates from 50\% to 100\% without skill regression. Code and benchmarks will be publicly released.
}
\renewcommand{\checkdataformat}[2][]{{\small {\checkdatafont\sffamily\bfseries #1}\quad #2}}

\titlecontents{appendixsection}[1.5em]
  {\addvspace{.25\baselineskip}\color{saiblue}\bfseries}
  {\contentslabel{1.5em}}{}
  {\hfill\contentspage[\color{black}\thecontentspage]}
\titlecontents{appendixsubsection}[3.25em]
  {\color{saiblue}}
  {\contentslabel{2.15em}}{}
  {\color{black}\titlerule*[.7em]{.}\contentspage}

\begin{document}
\noindent
\includegraphics[height=12mm]{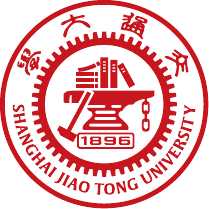}\hspace{5mm}%
\includegraphics[height=12mm,trim=106bp 145bp 88bp 86bp,clip]{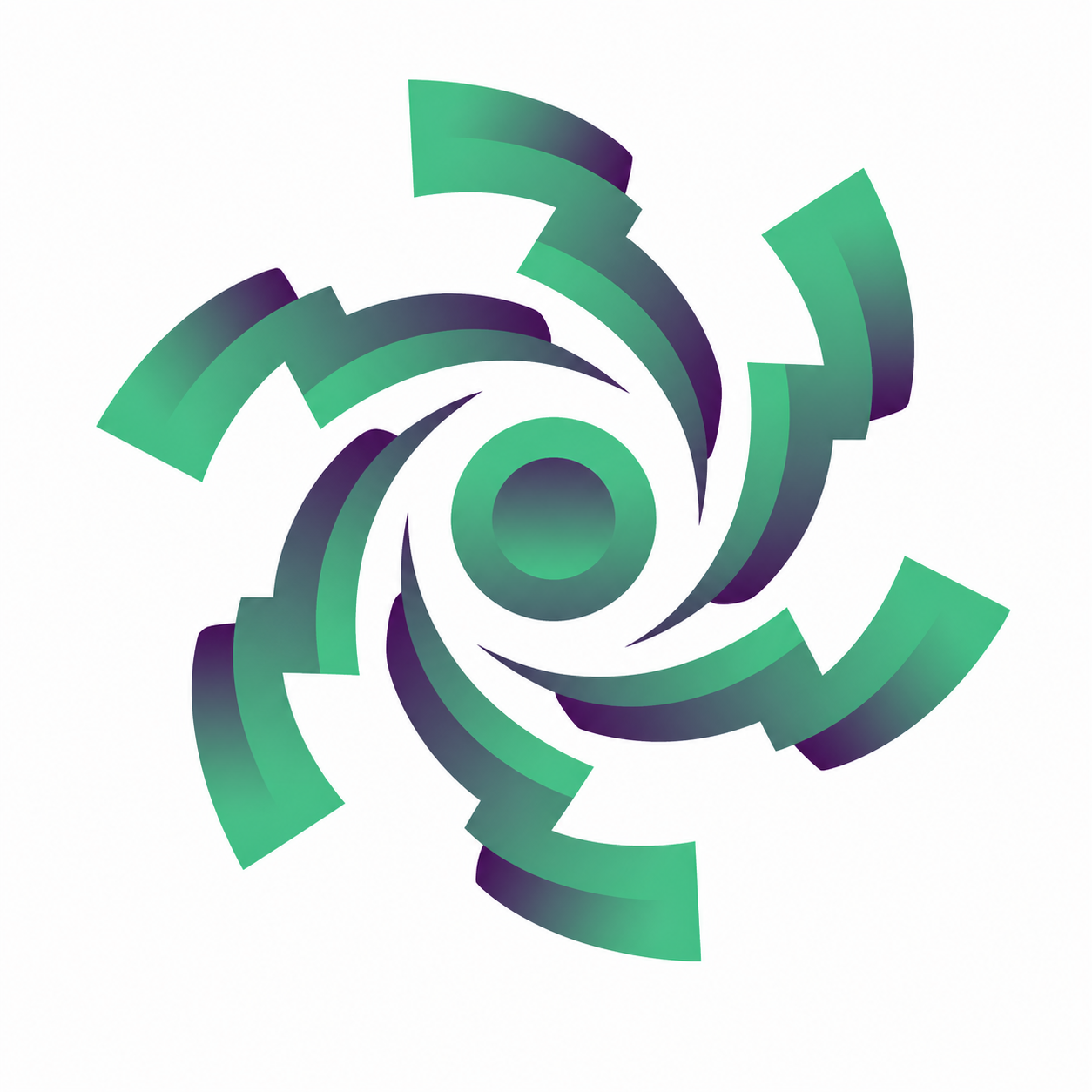}\hspace{5mm}%
\includegraphics[height=12mm,trim=23bp 45bp 23bp 57bp,clip]{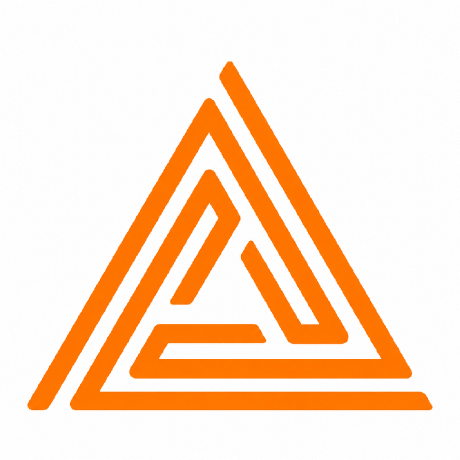}\hspace{5mm}%
\includegraphics[height=12mm,trim=29bp 0bp 29bp 0bp,clip]{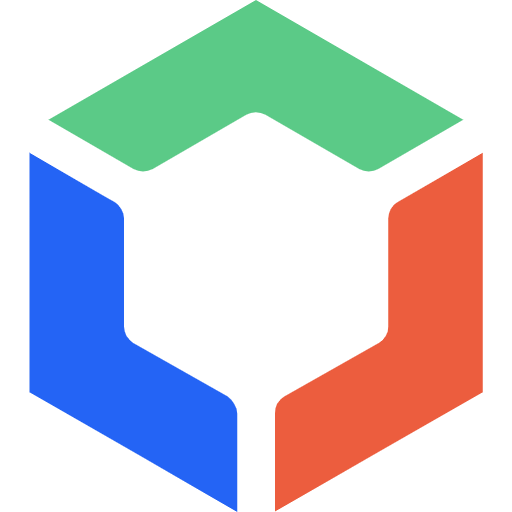}\hspace{5mm}%
\includegraphics[height=12mm,trim=49bp 50bp 200bp 49bp,clip]{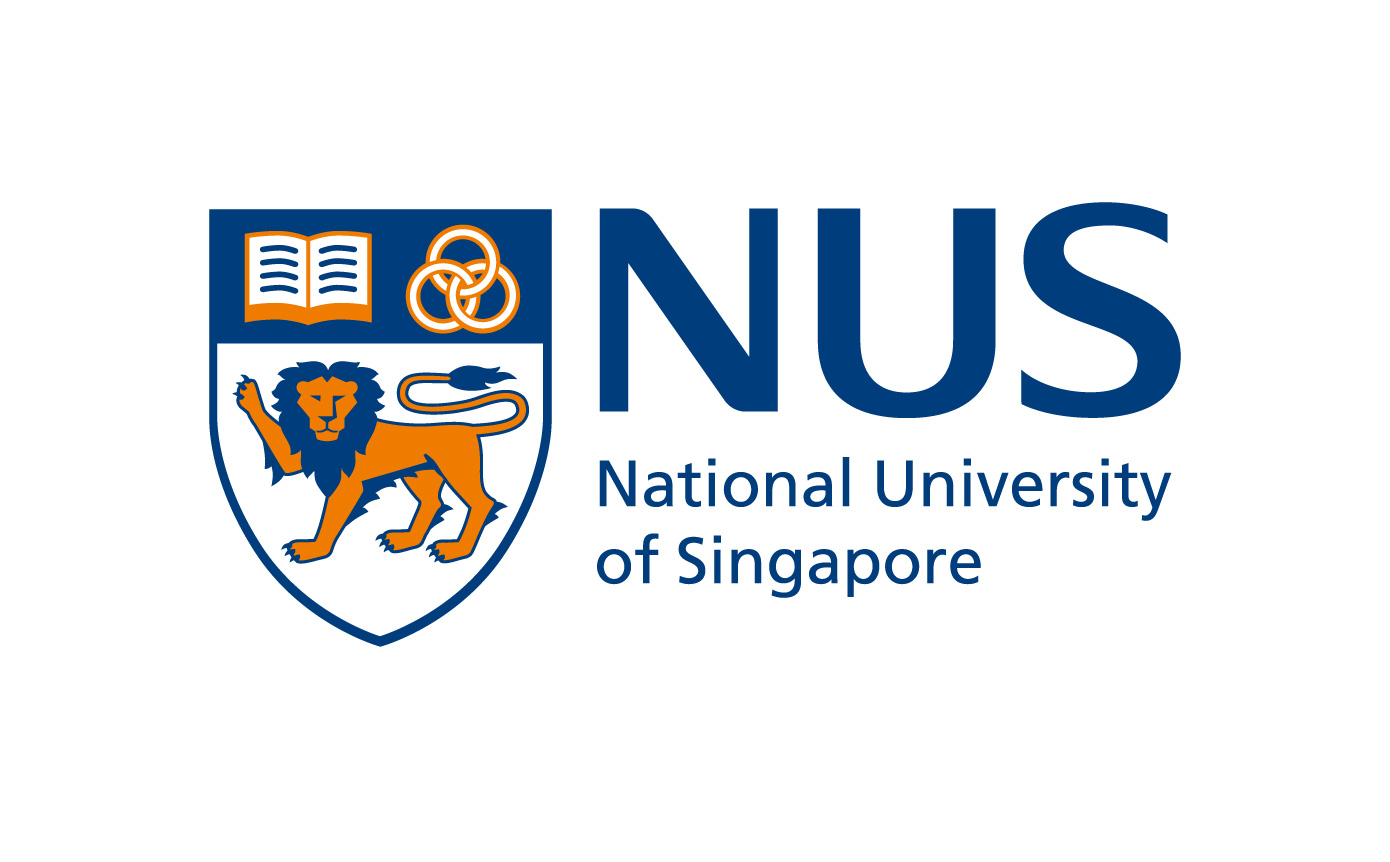}\par
\vspace{4mm}
\maketitle
\vspace{-6.5mm}
\Needspace{4\baselineskip}
\section{Introduction}

Embodied intelligence has advanced rapidly at the decision-making levels, ranging from foundation-model agents (System2) that plan multi-step household tasks~\cite{liang2026robofoundry,wei2026scoper,yang2026robotworld} to embodied policies (System1) pretrained on pooled multi-robot datasets~\cite{ghosh2024octo,rdt,open-x-embodiment}. Translating these upstream decisions into physical interaction requires coordinating diverse degrees of freedom, whether tracking targets during mobile manipulation~\cite{ha2025umilegs}, orchestrating bimanual dexterous hands~\cite{jiang2025dexmimicgen}, traversing uneven terrain~\cite{jia2026logo,li2026kivi}, or stabilizing dynamic aerial maneuvers~\cite{xie2025kungfubot}. Although cross-embodiment pretraining shares experience across platforms during training~\cite{open-x-embodiment,rdt}, deployed models still issue commands in robot-specific action spaces at runtime. Consequently, a fundamental execution gap persists between upstream intelligence and heterogeneous robot hardware.

Bridging this runtime gap requires more than simply splitting a system into a high-level policy and a low-level controller. Although recent hierarchical frameworks separate upstream policies from downstream whole-body or skill controllers, their intermediate interfaces remain bound to narrow morphological assumptions. Gripper-centric interfaces transmit only end-effector trajectories and assume identical parallel grippers across platforms~\cite{legato,ha2025umilegs}, whereas humanoid whole-body trackers rely on latent motion tokens or morphology-specific keypoints that omit multifingered hand geometry and manipulation transfer~\cite{zhang2026xwbc,ji2026exbody2}. Other cross-embodiment pipelines convert demonstrations offline in simulation and retrain a separate policy for each target robot~\cite{cei}. When a target robot retains its own native arm, dexterous hand, or legged base without task demonstrations, existing interfaces cannot express base, whole-body, foot, and finger targets in a single runtime protocol, leaving unclear how deployment geometry and visual appearance govern zero-shot policy reuse. At the same time, upper-level policies and low-level controllers remain coupled in closed loop during execution. Even when policy weights are frozen, upgrading a controller alters trajectories and contact states, which shifts subsequent observations and prompts the policy to generate different future actions~\cite{liang2026agentic}. Judging controller upgrades solely by closed-loop task success therefore confounds execution gains with policy drift, preventing clear verification of skill retention or error attribution across target decoding, kinematic solving, and physical tracking. \emph{Then, can a single runtime action protocol decouple upstream intent from embodiment mechanics across diverse morphologies, enabling both zero-shot model reuse and regression-free controller evolution?}

\begin{figure}[!t]
\centering
\includegraphics[width=\textwidth,trim=7.5bp 5bp 7.5bp 0,clip]{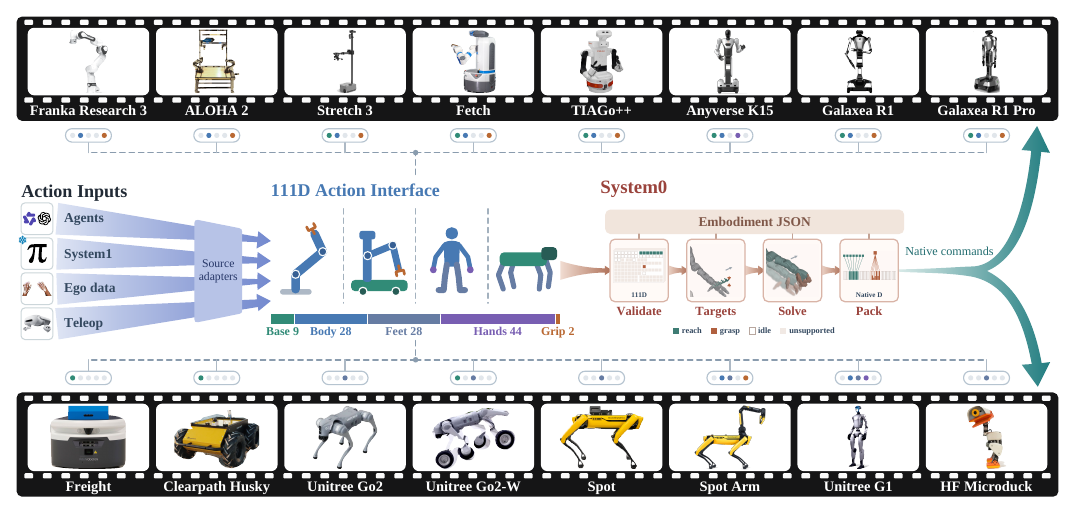}\par
\nointerlineskip
\setlength{\abovecaptionskip}{4pt}
\caption{\textbf{The Unified-System0 architecture.}
Teleoperation, egocentric demonstrations, and models at different levels send action targets to System0 through the 111D Action Interface. The two rows of photographs show example robot embodiments.}
\label{fig:architecture}
\end{figure}

To answer this question, we propose \emph{Unified-System0} (US0), a general-purpose runtime execution framework illustrated in Fig.~\ref{fig:architecture}. Rather than tying upstream models to robot-specific joint channels or shared grippers, US0 translates heterogeneous action inputs from teleoperation, egocentric human demonstrations, System1 policies, and System2 agents into a single extensible \emph{111D Action Interface} (Sec.~\ref{sec:unify-action-protocol}). Each action frame unifies base motion, body and foot pose increments, 22-DoF canonical hand shapes, and gripper openings under common physical conventions, accompanied by separate capability and observation masks that distinguish absent robot links from unobserved demonstration channels and scale naturally to multi-legged robots. On the robot side, each platform's System0 binds these shared targets to its kinematic chain, jointly solving bounded whole-body optimization, retargeting finger-to-palm keypoint geometry across dexterous hands, and reprojecting world-frame targets at every physics substep to counter base drift and contact disturbances (Sec.~\ref{sec:unify-effectors}). Because this physical contract preserves the exact meaning and timing of every command, frozen System1 policies and closed-loop System2 agents deploy directly onto new robots through geometric alignment, while System0 controllers upgrade cleanly on identical command streams with stage-wise error tracing (Sec.~\ref{sec:unify-fidelity-upgrades}).

We validate US0 across simulation and physical hardware along three axes matching these design goals (Sec.~\ref{sec:experiments}). First, testing protocol expressiveness across morphologies, the same 111D representation replays a single teleoperated manipulation sequence across four distinct robots, transfers an egocentric human demonstration to a physical Kitt15 robot, retargets canonical hand poses across four multifingered hand designs for precision and bimanual manipulation, and drives dynamic whole-body maneuvers including Unitree Go2 triple jumps and Unitree G1 inversions. Second, on 50 RoboTwin tasks, full geometric alignment raises a frozen System1 policy's mean zero-shot success across three arms from 17.8\% to 57.9\%. On 10 BEHAVIOR-1K whole-body mobile manipulation tasks, zero-shot skill completion averages 36.67\% across the three target robots. GPT (System2) solves household tasks in closed loop on three of four mobile manipulators. Third, isolating controller evolution from policy drift via paired replay of identical 111D command streams raises mobile manipulation success on our custom-designed dual-arm mobile manipulator PETAL across 100 tasks from 38\% to 44\% and lifts dynamic locomotion pass rates on Go2 from 50\% to 100\% across eight trajectories without losing any previously mastered motion.

In summary, our main contributions are threefold. \(\spadesuit\)~\textbf{Unified runtime action protocol.} We introduce the extensible \emph{111D Action Interface} with separate capability and observation masks, unifying multi-source human, policy, and agent intents across arms, dexterous hands, wheeled bases, and multi-legged robots. \(\spadesuit\)~\textbf{Embodiment-aware execution and decoupled evolution.} We design System0 to map shared targets into native commands via bounded whole-body optimization, geometric hand retargeting, and substep feedback, paired with fixed-command replay and stage-wise error tracing for regression-free controller upgrades. \(\spadesuit\)~\textbf{Broad simulation and hardware validation.} Across more than a dozen robotic platforms, we demonstrate unified motion execution, quantify geometric and visual factors in zero-shot policy reuse, and isolate pure execution gains across controller versions. We will make all code, experimental setups, and associated benchmarks publicly available.

\section{Related Work}

\subsection{Unified Action Interfaces}

Cross-embodiment learning efforts such as Open X-Embodiment~\cite{open-x-embodiment} and RDT-1B~\cite{rdt} align multi-robot data during \emph{training}, yet deployed policies still require robot-specific adaptation at runtime. Existing runtime interfaces cover only narrow slices of this gap (Tab.~\ref{tab:action-interface-comparison}), with LEGATO~\cite{legato} and UMI-on-Legs~\cite{ha2025umilegs} assuming identical parallel grippers, X-WBC~\cite{zhang2026xwbc} and Dyna-2.1~\cite{dyna2026urr} omitting multifingered hand geometry or manipulation transfer, and RobotWorld~\cite{yang2026robotworld} retaining robot-specific channels. In contrast, our 111D Action Interface unifies base, whole-body, individual foot, 22-DoF hand, and gripper targets with capability and observation masks in one extensible runtime contract.

\subsection{Cross-Embodiment Policy Transfer}

Prior retargeting methods map human demonstrations across robots and hands through shared spaces in HAT~\cite{hat}, tool-center calibration in UMI~\cite{chi2024umi}, fingertip contact correction in UniDex~\cite{unidex}, and trajectory optimization in CEI~\cite{cei}, yet they generally rely on common grippers, single-arm hand swaps, or offline retraining per target robot. Meanwhile, closed-loop agent studies such as RobotWorld~\cite{yang2026robotworld} and SCOPER~\cite{wei2026scoper} focus on high-level planning rather than deployment geometry or visual transfer bottlenecks. Other studies examine how policies anticipate action outcomes~\cite{wang2026wave0}, follow instructions~\cite{guo2026robofollow,yin2026gsr}, and recombine familiar skills~\cite{zhang2026robocombine}. By pairing a shared protocol with embodiment-aware System0 execution, US0 transfers frozen System1 policies and closed-loop System2 agents directly across heterogeneous robots without target demonstrations.

\subsection{Whole-Body Control and Evolution}

Hierarchical robotic stacks pair upstream decision modules with whole-body controllers~\cite{ha2025umilegs,ji2026exbody2,xie2025kungfubot}, where execution timing and tracking strongly govern task success, as seen when disabling latency matching in UMI~\cite{chi2024umi} dropped tossing success from 87.5\% to 57.5\%. However, upgrading controllers without skill regression remains difficult because fine-tuning can degrade other motions~\cite{ji2026exbody2} and closed-loop trajectory changes shift subsequent observations and upstream commands~\cite{liang2026agentic}. US0 resolves this confounding by preserving identical 111D command semantics and timestamps across controller versions, enabling paired fixed-command replay and three-stage error tracing.

\section{Unified-System0}
\label{sec:unify-system0}

We aim to build a cross-morphology runtime interface that separates task-space intent preserved upstream from joint motions solved per robot, so demonstrations and frozen policies transfer across embodiments and controllers can be compared independently on identical commands. For example, advancing a right palm by \(5\,\mathrm{cm}\) from its previous target along the base forward axis expresses the same task-space intent across teleoperation, egocentric video, System1, and System2, whereas robots with different arm lengths, postures, or bases must solve distinct joint trajectories to realize it. \emph{Unified-System0} (US0) formalizes this boundary at step \(t\) (Fig.~\ref{fig:architecture}) via
\begin{equation}
\begin{aligned}
  (a_t,\eta_t) &= \mathcal{A}_r(x_{\leq t}^{r};K_r),\\
  (u_t^e,z_t) &= \mathcal{D}_v^{e}(a_t,\eta_t,z_{t-1},s_t^e;C_e),
\end{aligned}
\label{eq:unify-chain}
\end{equation}
where changing the source, robot, or controller varies \(r\), \(e\), or \(v\) independently. From input history \(x_{\leq t}^{r}\) and calibration \(K_r\), adapter \(\mathcal{A}_r\) outputs target \(a_t\in\mathbb{R}^{111}\) and metadata \(\eta_t\) (\(\Delta t_t\), timestamps, and masks), while executor \(\mathcal{D}_v^e\) uses configuration \(C_e\) (\emph{Embodiment JSON}) to update its maintained target state \(z_{t-1}\to z_t\) and compute native commands \(u_t^e\) from measured state \(s_t^e\). Yet simply defining a 111D vector cannot achieve cross-robot reuse or fair controller comparison without resolving three challenges in heterogeneous semantics (Sec.~\ref{sec:unify-action-protocol}), kinematic and drift mismatches (Sec.~\ref{sec:unify-effectors}), and closed-loop confounding (Sec.~\ref{sec:unify-fidelity-upgrades}).

\begin{table}[!t]
\centering
\caption{\textbf{Comparison of action interfaces across human inputs, physical execution, policy transfer, and~agent~control.}}
\label{tab:action-interface-comparison}
\begingroup
\renewcommand{\textbf}[1]{{\bfseries #1}}
\hypersetup{citecolor=black}
\fontsize{7.3}{8.25}\selectfont
\setlength{\tabcolsep}{1.8pt}
\renewcommand{\arraystretch}{1.02}
\def\yes{\ensuremath{\checkmark}}
\def\nr{\ding{55}}
\begin{tabular*}{\textwidth}{@{\extracolsep{\fill}}ll*{8}{c}@{}}
\toprule
 & & \multicolumn{4}{c}{\usTableHead{Human input}} & \multicolumn{2}{c}{\usTableHead{Action execution}} & \multicolumn{2}{c}{\usTableHead{Policies and agents}}\\
\cmidrule(lr){3-6}\cmidrule(lr){7-8}\cmidrule(l){9-10}
\usTableHead{Work} & \textbf{\usFixedHead[l]{Shared action representation}} & \usFixedHead{Teleop.} & \usFixedHead{Ego demo} & \usFixedHead{Body motion} & \usFixedHead{UMI} & \usFixedHead{\shortstack{Multifinger\\hand shape}} & \usFixedHead{\shortstack{Whole-body\\coordination}} & \usFixedHead{\shortstack{Frozen policy\\cross-robot transfer}} & \usFixedHead{\shortstack{Closed-loop\\agent execution}}\\
\midrule
RDT-1B~\cite{rdt} & 128D physical quantities & \yes & \nr & \nr & \nr & \nr & \nr & \nr & \nr\\
LEGATO~\cite{legato} & Relative gripper motion & \yes & \nr & \nr & \nr & \nr & \yes & \yes & \nr\\
UMI-on-Legs~\cite{ha2025umilegs} & End-effector trajectory & \nr & \nr & \nr & \yes & \nr & \yes & \yes & \nr\\
X-WBC~\cite{zhang2026xwbc} & Shared motion tokens & \yes & \nr & \yes & \nr & \nr & \yes & \nr & \nr\\
Dyna-2.1~\cite{dyna2026urr} & Key body poses & \yes & \yes & \yes & \yes & \nr & \yes & \nr & Single robot\\
RobotWorld~\cite{yang2026robotworld} & Robot-specific channels & \nr & \nr & \nr & \nr & \yes & \yes & \nr & Multiple robots\\
\midrule
\textbf{Unified-System0} & \textbf{111D action targets} & \yes & \yes & \yes & \yes & \yes & \yes & \yes & \textbf{Multiple robots}\\
\bottomrule
\end{tabular*}
\endgroup
\end{table}

\subsection{Unified 111D Action Protocol}
\label{sec:unify-action-protocol}

Unifying diverse sources and robots in one vector immediately raises two representation challenges. First, body subsystems obey conflicting temporal semantics, since mobile bases track velocities, limbs move via relative displacements, and hands hold postures. Second, missing values are ambiguous when sources observe partial bodies and robots lack certain limbs. Unlike gripper-only or token-only interfaces (Tab.~\ref{tab:action-interface-comparison}), \(a_t\in\mathbb{R}^{111}\) resolves the first issue by combining three update rules across five groups (Tab.~\ref{tab:payload}), so repeating an increment advances the target whereas repeating an absolute value holds posture. Spatial increments and base twists use the robot base frame (forward, left, up). \emph{Body increments} (\texttt{[0:28]}, 28D) store 7D pose increments \([\Delta x,\Delta y,\Delta z,\Delta q_x,\Delta q_y,\Delta q_z,\Delta q_w]\) in meters and unit quaternions from the prior target for the head, left palm, right palm, and waist, while \emph{foot increments} (\texttt{[83:111]}, 28D) store four 7D increments mapped to all four feet on quadrupeds, the last two on bipeds, and none on wheeled bases. \emph{Base motion} (\texttt{[28:37]}, 9D) gives body-frame linear velocity (\(\mathrm{m/s}\)), angular velocity (\(\mathrm{rad/s}\)), and the 3D step translation (\(\mathrm{m}\)) integrated via \(T^W_{B,t}=T^W_{B,t-1}\operatorname{Exp}(\widehat{\xi}_t\Delta t_t)\) from twist \(\xi_t=(v_t,\omega_t)\). \emph{Canonical hand shapes} and \emph{gripper openings} (\texttt{[37:83]}, 46D) specify absolute targets per side, pairing 22 mirrored canonical joint angles (\(\mathrm{rad}\), \(5,4,4,4,5\) from thumb to little finger) with 1D gripper widths (\(\mathrm{m}\)). Appending 7D foot slots extends this layout to \(83+7N\) dimensions for \(N\geq4\) legs without shifting indices once links and support are bound.

To resolve the second issue across PICO teleoperation, OmniEgoCap~\cite{cho2026omniegocap} egocentric reconstruction, calibrated UMI~\cite{chi2024umi} trajectories, System1 policies (predicting \(a_t\) directly or via a fixed converter), and System2 skill executors, \(\eta_t\) decouples hardware absence from partial sensing via two masks. Capability mask \(c_{e,j}\) disables execution on robot \(e\) for absent body parts, whereas observation mask \(\ell_{t,j}\) excludes unobserved channels and derived base translations from training supervision.

\begin{table}[!htbp]
\centering
\caption{\textbf{Action payload of the 111D Action Interface.} Zero-based index ranges include the start and exclude the end.}
\label{tab:payload}
\begingroup
\fontsize{9}{10}\selectfont
\setlength{\tabcolsep}{3pt}
\renewcommand{\arraystretch}{1.02}
\begin{tabularx}{\textwidth}{@{}llccc>{\raggedright\arraybackslash}X@{}}
\toprule
\usTableHead{Item} & \usTableHead{Field} & \usTableHead{Indices} & \usFixedHead{Dim.} & \usFixedHead{Units} & \usTableHead{Definition} \\
\midrule
Head pose & \texttt{head\_delta} & \texttt{[0:7]} & 7 & \(\mathrm{m}\), unitless & Pose increment at the head reference point. \\
Left end effector & \texttt{left\_ee\_delta} & \texttt{[7:14]} & 7 & \(\mathrm{m}\), unitless & Left palm pose increment. \\
Right end effector & \texttt{right\_ee\_delta} & \texttt{[14:21]} & 7 & \(\mathrm{m}\), unitless & Right palm pose increment. \\
Waist pose & \texttt{waist\_delta} & \texttt{[21:28]} & 7 & \(\mathrm{m}\), unitless & Waist pose increment for the whole-body solve. \\
Base linear velocity & \texttt{base\_linear\_velocity} & \texttt{[28:31]} & 3 & \(\mathrm{m/s}\) & \([v_x,v_y,v_z]\) in the base frame at step start. \\
Base angular velocity & \texttt{base\_angular\_velocity} & \texttt{[31:34]} & 3 & \(\mathrm{rad/s}\) & \([\omega_x,\omega_y,\omega_z]\) in the base frame at step start. \\
Base displacement & \texttt{base\_delta\_xyz} & \texttt{[34:37]} & 3 & \(\mathrm{m}\) & \([\Delta x,\Delta y,\Delta z]\) from integrating base velocity over the step. \\
Left hand shape & \texttt{left\_hand} & \texttt{[37:59]} & 22 & \(\mathrm{rad}\) & Absolute target joint angles for the left hand. \\
Left gripper opening & \texttt{left\_gripper\_width} & \texttt{[59:60]} & 1 & \(\mathrm{m}\) & Target distance between the left gripper's inner finger surfaces. \\
Right hand shape & \texttt{right\_hand} & \texttt{[60:82]} & 22 & \(\mathrm{rad}\) & Absolute target joint angles for the right hand. \\
Right gripper opening & \texttt{right\_gripper\_width} & \texttt{[82:83]} & 1 & \(\mathrm{m}\) & Target distance between the right gripper's inner finger surfaces. \\
\midrule
Foot 1 & \texttt{foot1\_delta} & \texttt{[83:90]} & 7 & \(\mathrm{m}\), unitless & Left forefoot on quadrupeds. Disabled on bipeds. \\
Foot 2 & \texttt{foot2\_delta} & \texttt{[90:97]} & 7 & \(\mathrm{m}\), unitless & Right forefoot on quadrupeds. Disabled on bipeds. \\
Foot 3 & \texttt{foot3\_delta} & \texttt{[97:104]} & 7 & \(\mathrm{m}\), unitless & Left hind foot on quadrupeds or left foot on bipeds. \\
Foot 4 & \texttt{foot4\_delta} & \texttt{[104:111]} & 7 & \(\mathrm{m}\), unitless & Right hind foot on quadrupeds or right foot on bipeds. \\
\bottomrule
\end{tabularx}
\endgroup
\end{table}

\enlargethispage{-7pt}
\subsection{Embodiment-Aware System0 Execution}
\label{sec:unify-effectors}

Even with shared targets \(a_t\), physical execution across morphologies faces three obstacles. Accumulating increments onto lagging measured poses would distort upstream trajectories, canonical targets have no direct joint mapping across heterogeneous limbs and coupled hands, and low-rate base drift during mobile manipulation pulls base-relative arm targets off world objects. To prevent lag-induced target drift, \(\mathcal{D}_v^e\) binds enabled reference points \(k\in\mathcal{K}_e\) via \(C_e\), initializes \(z_0\) from forward kinematics of \(s_0^e\), and accumulates increments onto its maintained target state \(z_{t-1}\) in base frame \(B\),
\begin{equation}
 p^{B,*}_{k,t} = p^{B,*}_{k,t-1}+\Delta p_{k,t}, \qquad
 R^{B,*}_{k,t} = \Delta R_{k,t}\,R^{B,*}_{k,t-1},
\label{eq:accumulate}
\end{equation}
holding uncommanded limbs fixed relative to the base via identity increments. To resolve limb and hand mismatch within hardware limits, System0 jointly optimizes whole-body joint targets \(q_t^*\) bounded relative to prior command \(q_{t-1}^{\mathrm{cmd}}\),
\begin{equation}
\begin{aligned}
q_t^* \in \arg\min_q\;&
 \sum_{k\in\mathcal K_e}\|W_k e_{k,t}(q)\|_2^2
 +\lambda\|q-q_{\mathrm{nom}}\|_2^2\\
\mathrm{s.t.}\;& q_{\min}\le q\le q_{\max},\;\;
 |q-q_{t-1}^{\mathrm{cmd}}|\le\dot q_{\max}\Delta t_t ,
\end{aligned}
\label{eq:ik}
\end{equation}
where \(e_{k,t}(q)\) stacks weighted position and logarithmic rotation errors and \(\lambda\) regularizes toward \(q_{\mathrm{nom}}\). Meanwhile, parallel grippers clip widths to travel limits, and multifingered hands apply per-pair affine calibrations \((A_{e,r},b_{e,r})\) to map canonical finger-to-finger and finger-to-palm vectors into target-hand frames, solving for feasible actuated angles with temporal smoothing under URDF coupling constraints~\cite{dex-retargeting} while preserving lossless canonical angle decoding.

To counter low-rate base drift between upstream updates, \(\mathcal{D}_v^e\) lifts each period's end-effector target into a fixed world pose \(T^{W,*}_{k,t}\) via the commanded base pose, then reprojects it at every physics substep \(j\) using measured base pose \(T^{W,\mathrm{meas}}_{B,t,j}\),
\begin{equation}
 T^{B,*}_{k,t,j}
   =\bigl(T^{W,\mathrm{meas}}_{B,t,j}\bigr)^{-1}T^{W,*}_{k,t},
\label{eq:substep-target}
\end{equation}
updating joint commands within Eq.~\eqref{eq:ik}'s rate bound so the arm actively compensates chassis error. Because this contract encapsulates internal solvers, \(\mathcal{D}_v^e\) can upgrade seamlessly to richer backends such as steering feedback and collision checking on PETAL or takeoff momentum planning on Go2.

\subsection{Policy Transfer and Controller Evolution}
\label{sec:unify-fidelity-upgrades}

\textbf{Overcoming deployment shift in zero-shot reuse.} Even under a shared action protocol, unaligned camera views and initial postures push observations out of distribution on a new robot. With System1 weights and normalization frozen, we align camera extrinsics, base frames, and initial end-effector poses on target robot \(e'\) before feeding its live observations in closed loop through \(\mathcal{D}_v^{e'}\), letting trajectories and System2 skill choices adapt online to each embodiment.

\textbf{Eliminating closed-loop confounding in controller upgrades.} Conversely, upgrading \(\mathcal{D}_v^e\to\mathcal{D}_{v'}^e\) in closed loop alters contact states and subsequent observations, confounding controller gains with policy drift. We isolate execution evolution by holding robot \(e\) and initial state fixed while replaying byte-identical sequences \(a_{1:T}\) at matched timestamps, testing both task gains and retention of prior successes. Comparing source \(p_t^{\mathrm{src}}\), decoded \(p_t^{\mathrm{rec}}\), command forward-kinematic \(p_t^{\mathrm{cmd}}\), and measured \(p_t^{\mathrm{act}}\) poses in one frame further localizes errors across reconstruction (\(\|p_t^{\mathrm{rec}}-p_t^{\mathrm{src}}\|_2\)), kinematic solving (\(\|p_t^{\mathrm{cmd}}-p_t^{\mathrm{rec}}\|_2\)), and physical tracking (\(\|p_t^{\mathrm{act}}-p_t^{\mathrm{cmd}}\|_2\)).

\captionsetup[figure]{skip=5pt}
\hypersetup{bookmarksdepth=4}

\section{Experiments}
\label{sec:experiments}

We evaluate Unified-System0 (US0) across protocol expressiveness (Sec.~\ref{sec:exp-expressiveness}), cross-embodiment reuse (Sec.~\ref{sec:cross-robot-performance}), and independent System0 upgrades (Sec.~\ref{sec:controller-versions}).

\subsection{Protocol Expressiveness Across Sources and Bodies}
\label{sec:exp-expressiveness}

\subsubsection{Multi-Source Human Demonstration Transfer}

\phantomsection\paragraph{Cross-Robot Replay of Teleoperation Commands}
To test whether one runtime protocol preserves spatial intent across sources and robots, we replayed one PICO teleoperation sequence from BEHAVIOR-1K across Fetch, R1 Pro, Galaxea R1, and Kitt15. We recorded the commands as an operator controlled the robot in real time and judged all four replays by the same task objective and action criteria.

\begin{figure}[!hb]
\centering
\includegraphics[width=.82\linewidth]{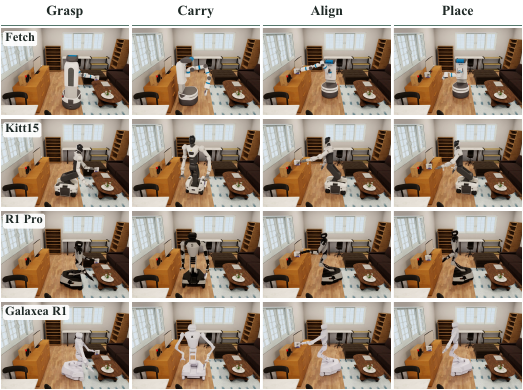}
\caption{\textbf{Cross-robot teleoperation replay in modem installation.}
From top to bottom, the rows show Fetch, Kitt15, R1 Pro, and Galaxea R1 executing commands from the same teleoperated demonstration. From left to right, the columns show grasping, carrying, aligning, and placing the object.}
\label{fig:teleoperation-embodiments}
\end{figure}

In modem installation (Fig.~\ref{fig:teleoperation-embodiments}), every robot's System0 reproduced the grasp, carry, align, and place sequence from identical 111D targets. Each robot reached the object with a different combination of base position and arm posture. Figs.~\ref{fig:teleoperation-vacuum-grasp} and~\ref{fig:teleoperation-task-examples} show additional replays for grasping a vacuum cleaner, placing a book, and shelving toys.

\begin{figure}[!ht]
\centering
\includegraphics[width=\linewidth]{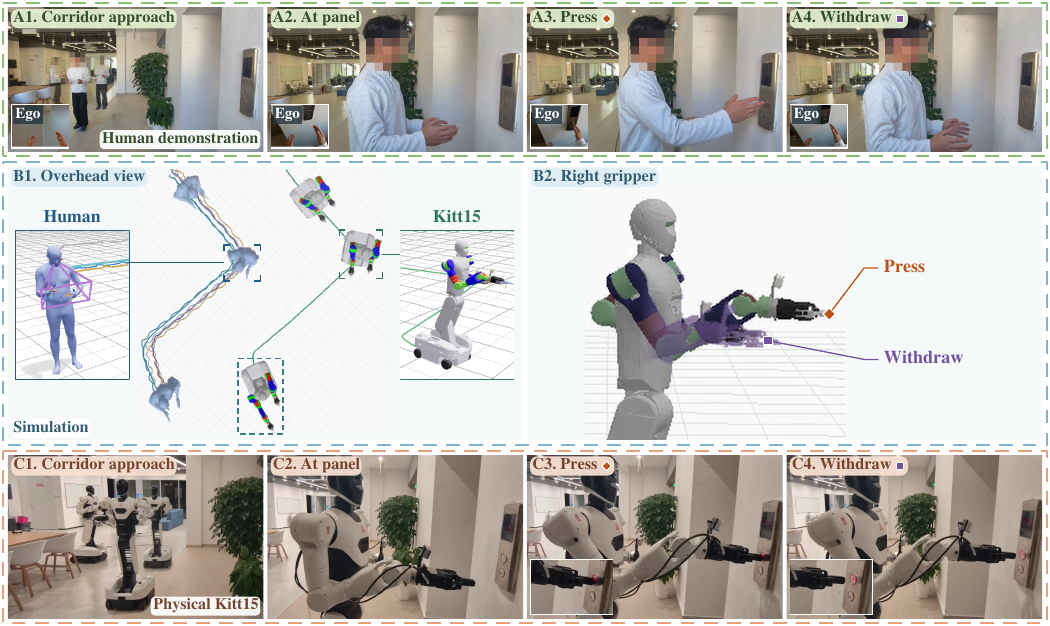}
\caption{\textbf{Egocentric human-to-hardware transfer.} A1--A4 show the human demonstration, with egocentric views inset at lower left. The MuJoCo replay shows the paths of the human and Kitt15 (B1) and the right gripper poses during the press and withdrawal (B2). C1--C4 show the corresponding stages on the physical robot. Diamonds mark the press and squares mark withdrawal.}
\label{fig:ego-kitt15-elevator}
\end{figure}

\FloatBarrier
\Needspace{12\baselineskip}
\begingroup
\hyphenpenalty=500
\begin{wrapfigure}[11]{r}{.435\linewidth}
\vspace{-.25\intextsep}
\centering
\includegraphics[width=\linewidth]{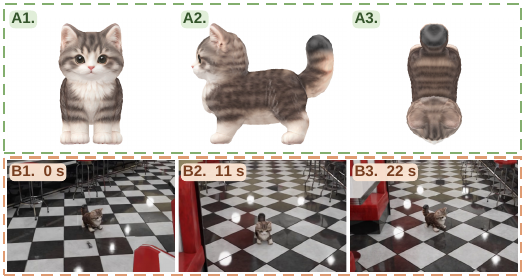}
\caption{\textbf{Indoor navigation with Lionchaw.} A1--A3 show front, left, and top views. B1--B3 show one replay at 0, 11, and 22 seconds.}
\label{fig:companion-extension}
\end{wrapfigure}
The same interface also supports our custom robots, including the PETAL home service robot and Lionchaw, a cat-like quadruped with 17 actuated joints (Fig.~\ref{fig:companion-extension}). We replayed 12 Go2 navigation routes on Lionchaw in BEHAVIOR. Encoded forward speed, lateral speed, and yaw rate matched the source recording at every frame. On all 12 routes, the final position error was below \(1\,\mathrm{cm}\) and the heading error below \(1^\circ\).

\phantomsection\paragraph{Human-to-Robot Transfer of Egocentric Demonstrations}

Next, we reconstructed human motion from an egocentric video. We retargeted the motion in MuJoCo and encoded it as 111D base and right-hand targets. The replay shows the human and robot approach paths and the gripper poses during the press and withdrawal (Fig.~\ref{fig:ego-kitt15-elevator}). System0 then executed these targets on a physical Kitt15, which approached the elevator panel and pressed the call button.
\par\endgroup

US0 thus transferred human demonstrations across simulated and physical platforms without requiring a new demonstration for each robot.

\Needspace{6\baselineskip}
\subsubsection{Dexterous and Dynamic Whole-Body Execution}

To test whether one task-space protocol spans fine multifingered contact and agile legged motion, we evaluated four hand designs and three legged robots.

\begingroup
\titlespacing*{\paragraph}{0pt}{1.5ex plus .4ex minus .2ex}{.4em}
\begin{wrapfigure}[18]{r}{.495\linewidth}
\vspace{-\intextsep}
\centering
\includegraphics[width=\linewidth]{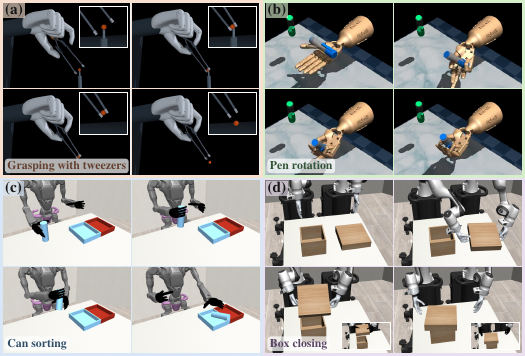}
\caption{\textbf{Single-hand, bimanual, and cross-hand manipulation.} (a) Revo2 grasps and releases a ball with tweezers. Insets show the tips. (b) The Shadow Hand rotates a pen in its palm. (c) GR-1 sorts a can with its Fourier hands. (d) Two Revo2 hands close a box. Insets show the Inspire demonstration at the same instants.}
\label{fig:dexterous-hand-replay}
\end{wrapfigure}
\phantomsection\paragraph{Dexterous Manipulation Across Hand Designs}
The protocol specifies 22 target angles per hand on a canonical skeleton. Using the retargeting procedure in Sec.~\ref{sec:unify-effectors}, System0 mapped each pose to the actuated joints of the target hand and issued native commands. We first tested two single-hand tasks (Fig.~\ref{fig:dexterous-hand-replay}(a)--(b)). Revo2 followed scripted targets to grasp, hold, and release a 6-mm ball with tweezers while retaining its grip on the tool. The Shadow Hand rotated a pen in its palm using targets from an Adroit human demonstration~\cite{rajeswaran2018dexterity}. In bimanual can sorting, GR-1 passed a can from one Fourier hand to the other (Fig.~\ref{fig:dexterous-hand-replay}(c)). We then tested whether a bimanual demonstration transferred across hand designs. We encoded an Inspire-hand demonstration from DexMimicGen~\cite{jiang2025dexmimicgen} as canonical targets. In Fig.~\ref{fig:dexterous-hand-replay}(d), two Revo2 hands close the box by replaying the same targets.

\par\endgroup

\phantomsection\paragraph{Dynamic Whole-Body Control}
\label{sec:go2-jump-motion}

\begin{figure}[!ht]
\centering
\includegraphics[width=\columnwidth]{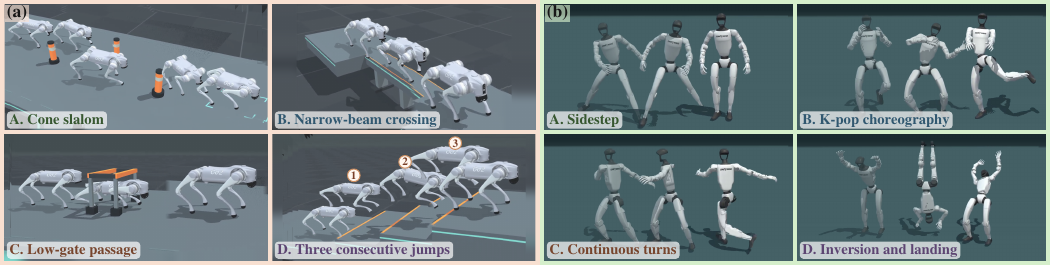}
\caption{\textbf{Whole-body motion on Go2 and G1.} (a) Go2 weaves between cones, crosses a narrow beam, passes under a low gate, and performs three consecutive jumps. Markers 1--3 indicate the airborne phase of each jump. (b) G1 sidesteps, performs K-pop choreography, turns continuously, and lands from an inversion.}
\label{fig:go2-obstacle-tasks}
\end{figure}

In MuJoCo, Unitree Go2 used only 111D trunk and foot targets to weave between cones, cross a narrow beam, crawl under a low gate, and make three consecutive jumps (Fig.~\ref{fig:go2-obstacle-tasks}(a)). To clear the gate, Go2 lowered its base while moving its stance feet upward relative to the base, maintaining ground contact. With the posture prior \(q_{\mathrm{nom}}\) in Eq.~\eqref{eq:ik}, Unitree G1 used the same interface for sidesteps, choreography, continuous turns, and an inversion followed by a landing (Fig.~\ref{fig:go2-obstacle-tasks}(b)). Appendix~\ref{app:motion-control} reports additional free-base trials on Go2, MicroDuck, and G1.

\Needspace{7\baselineskip}
\subsection{Cross-Embodiment Policy and Agent Reuse}
\label{sec:cross-robot-performance}

\subsubsection{Zero-Shot System1 Transfer}

We trained one System1 policy per benchmark on a single source robot. With the policy weights and normalization statistics frozen (Sec.~\ref{sec:unify-fidelity-upgrades}), we varied deployment geometry on RoboTwin and robot appearance on BEHAVIOR-1K.

\begingroup
\captionsetup[table]{skip=6pt}
\setlength{\parskip}{3pt plus 1pt minus 1pt}
\setlength{\intextsep}{8pt plus 2pt minus 2pt}
\titlespacing*{\paragraph}{0pt}{1.5ex plus .4ex minus .2ex}{.4em}
\phantomsection\paragraph{Zero-Shot Tabletop Transfer on RoboTwin}

We trained System1 solely on ALOHA-AgileX using Clean and Random data from 50 RoboTwin tasks~\cite{chen2025robotwin}. The policy took end-effector poses as state and predicted pose increments. It achieved 75.87\% success on ALOHA-AgileX. We then deployed it zero-shot on ARX-X5, Franka Panda, and UR5-WSG via US0 (Tab.~\ref{tab:system1-robotwin}).

Mean success across the three target arms rose from 17.83\% with all alignments disabled to 40.32\% when we adjusted the initial joints to match the source tool pose. Aligning the wrist-camera extrinsics as well raised the mean to 45.08\%. For full alignment, we also moved each arm as a rigid unit to match the source base pose. Mean success then reached 57.92\% (Tab.~\ref{tab:system1-robotwin-aggregate}).
Full alignment gave the best result on every arm without target-robot demonstrations. Success rose from 12.28\% to 54.43\% on Franka Panda and from 11.38\% to 58.97\% on UR5-WSG. On ARX-X5, adding camera alignment after matching the tool pose reduced success from 37.43\% to 34.40\%. Aligning the base as well raised it to 60.38\%.

\begin{table}[!htb]
\centering
\begin{minipage}[t]{.505\linewidth}
\captionsetup{type=table}
\caption{\textbf{Frozen-policy transfer on 50 RoboTwin tasks.} Clean and Random receive equal weight.}
\label{tab:system1-robotwin}
\centering
\fontsize{8.2}{9.5}\selectfont
\renewcommand{\bffont}{}
\setlength{\tabcolsep}{1.25pt}
\renewcommand{\arraystretch}{1.04}
\begin{tabular*}{\linewidth}{@{\extracolsep{\fill}}*{7}{c}@{}}
\toprule
 & \multicolumn{3}{c}{\usTableHead{Alignment}} & \multicolumn{3}{c}{\usTableHead{Success rate (\%)}} \\
\cmidrule(lr){2-4}\cmidrule(l){5-7}
\usTableHead{Robot} & \usTableHead{Base} & \usTableHead{End effector} & \usTableHead{Camera} & \usTableHead{Clean} & \usTableHead{Random} & \usTableHead{Average} \\
\midrule
ALOHA-AgileX & \multicolumn{3}{c}{\emph{Source baseline}} & 75.58 & 76.16 & 75.87 \\
\midrule
ARX-X5 & \ding{51} & \ding{51} & \ding{51} & \textbf{58.76} & \textbf{62.00} & \textbf{60.38} \\
 & \ding{55} & \ding{51} & \ding{51} & 30.96 & 37.83 & 34.40 \\
 & \ding{55} & \ding{51} & \ding{55} & 37.10 & 37.76 & 37.43 \\
 & \ding{55} & \ding{55} & \ding{55} & 29.20 & 30.47 & 29.84 \\
\midrule
Franka Panda & \ding{51} & \ding{51} & \ding{51} & \textbf{53.49} & \textbf{55.36} & \textbf{54.43} \\
 & \ding{55} & \ding{51} & \ding{51} & 41.86 & 43.69 & 42.78 \\
 & \ding{55} & \ding{51} & \ding{55} & 35.64 & 36.46 & 36.05 \\
 & \ding{55} & \ding{55} & \ding{55} & 12.61 & 11.94 & 12.28 \\
\midrule
UR5-WSG & \ding{51} & \ding{51} & \ding{51} & \textbf{59.31} & \textbf{58.62} & \textbf{58.97} \\
 & \ding{55} & \ding{51} & \ding{51} & 58.27 & 57.84 & 58.06 \\
 & \ding{55} & \ding{51} & \ding{55} & 48.20 & 46.73 & 47.47 \\
 & \ding{55} & \ding{55} & \ding{55} & 11.97 & 10.78 & 11.38 \\
\bottomrule
\end{tabular*}
\end{minipage}\hfill%
\begin{minipage}[t]{.47\linewidth}
\captionsetup{type=table}
\caption{\textbf{Skill completion on BEHAVIOR-1K.} Bold values mark the best rate per target robot and metric.}
\label{tab:system1-behavior}
\centering
\fontsize{8.2}{9.5}\selectfont
\renewcommand{\bffont}{}
\setlength{\tabcolsep}{1.5pt}
\renewcommand{\arraystretch}{1.04}
\begin{tabular*}{\linewidth}{@{\extracolsep{\fill}}*{6}{c}@{}}
\toprule
 & & \multicolumn{4}{c}{\usTableHead{Skill completion rate (\%)}} \\
\cmidrule(l){3-6}
\usTableHead{Robot} & \usTableHead{Setting} & \usTableHead{Grasp} & \usTableHead{Lift} & \usTableHead{Open door} & \usTableHead{Overall} \\
\midrule
R1 Pro & \emph{Source baseline} & 50.0 & 76.7 & 90.0 & 74.0 \\
\midrule
R1 & Base & 40.0 & 53.3 & 20.0 & 44.0 \\
\addlinespace[4.94pt]
 & Base + R1 Pro skin & 40.0 & 56.7 & \textbf{50.0} & 52.0 \\
\addlinespace[4.94pt]
 & Mixed training & \textbf{60.0} & \textbf{66.7} & 40.0 & \textbf{60.0} \\
\midrule
PETAL & Base & 20.0 & 40.0 & \textbf{30.0} & 34.0 \\
\addlinespace[4.94pt]
 & Base + R1 Pro skin & \textbf{40.0} & 36.7 & 10.0 & 32.0 \\
\addlinespace[4.94pt]
 & Mixed training & \textbf{40.0} & \textbf{46.7} & 10.0 & \textbf{38.0} \\
\midrule
Kitt15 & Base & 10.0 & 13.3 & 10.0 & 12.0 \\
\addlinespace[4.94pt]
 & Base + R1 Pro skin & \textbf{30.0} & \textbf{20.0} & \textbf{40.0} & \textbf{26.0} \\
\addlinespace[4.94pt]
 & Mixed training & 0.0 & 13.3 & 0.0 & 8.0 \\
\bottomrule
\end{tabular*}
\end{minipage}
\end{table}

\phantomsection\paragraph{Zero-Shot Mobile Manipulation on BEHAVIOR-1K}

We trained System1 on R1 Pro demonstrations and evaluated three skills across ten BEHAVIOR-1K tasks~\cite{li2023behavior1k}. We ran 50 trials per robot in each setting (10 grasps, 30 lifts across objects, and 10 door openings). System1 completed 37 of 50 trials on R1 Pro (74\%). With each target robot's native appearance (\emph{Base}, Tab.~\ref{tab:system1-behavior}), zero-shot completion was 44\% on R1, 34\% on PETAL, and 12\% on Kitt15. We then changed only the rendered appearance of each target robot, keeping its kinematics, collision geometry, and controller fixed.

Rendering the R1 Pro skin raised mean zero-shot completion from 30.00\% to 36.67\%. R1 improved to 52\%, with door opening up from 20\% to 50\%, and Kitt15 improved to 26\%. On PETAL, grasp completion doubled from 20\% to 40\%, but overall completion fell from 34\% to 32\%.

In a separate control, we continued training with a \(9{:}1\) mix of source and cross-embodiment data (\mbox{Appendix~\ref{app:system1-transfer}}). Mixed training gave R1 and PETAL their best results (60\% and 38\%) with their native appearance. Kitt15 reached only 8\%, compared with 26\% for the frozen policy with the R1 Pro skin.

\Needspace{3\baselineskip}
\subsubsection{Closed-Loop System2 Reuse}

We coupled GPT (Astra 6.2, high) and Qwen3.8-27B-INT4 to the same 111D skill interface on four BEHAVIOR-1K mobile manipulators without per-robot tuning. Each agent ran the same ten tasks with up to 100 decisions per episode, using camera images and robot state to select skills for System0 to execute.

GPT solved 2/10 tasks on R1 Pro (mean terminal progress \(Q=0.417\)), 1/10 on PETAL (\(0.170\)), and 1/10 on Kitt15 (\(0.100\)). On Fetch it reached \(Q=0.087\) without completing a task (Tab.~\ref{tab:system2-task-completion}). GPT turned on the radio on R1 Pro, Kitt15, and PETAL (within ten decisions on PETAL) and microwaved popcorn on R1 Pro. Qwen solved only the radio task on R1 Pro (\(1/10\), \(Q=0.100\), Tab.~\ref{tab:system2-task-progress}).

Qwen spent 39.9\% of its decisions (1,568/3,925) on extra observations or pixel inspections, compared with 0.3\% for GPT (11/3,598, Tab.~\ref{tab:system2-decision-mix}). In a separate BEHAVIOR evaluation with an oracle System1, the SCOPER harness raised Qwen3.8-27B's success rate from 14.8\% to 43.3\%~\cite{wei2026scoper}.

\begin{table}[!htbp]
\centering
\begin{minipage}[t]{.58\linewidth}
\captionsetup{type=table}
\caption{\textbf{System2 performance on BEHAVIOR-1K.} We report tasks solved out of ten per embodiment and mean terminal~progress~\(Q\).}
\label{tab:system2-task-completion}
\centering
\footnotesize
\setlength{\tabcolsep}{2pt}
\begin{tabularx}{\linewidth}{@{}c*{4}{>{\centering\arraybackslash}X}@{}}
\toprule
 & \multicolumn{2}{c}{\usTableHead{GPT (Astra 6.2, high)}} & \multicolumn{2}{c}{\usTableHead{Qwen3.8-27B-INT4}} \\
\cmidrule(lr){2-3}\cmidrule(lr){4-5}
\usFixedHead{Embodiment} & \usTableHead{Solved} & \usTableHead{Mean \(Q\)} & \usTableHead{Solved} & \usTableHead{Mean \(Q\)} \\
\midrule
R1 Pro & 2/10 & 0.417 & 1/10 & 0.100 \\
Fetch & 0/10 & 0.087 & 0/10 & 0.000 \\
Kitt15 & 1/10 & 0.100 & 0/10 & 0.000 \\
PETAL & 1/10 & 0.170 & 0/10 & 0.000 \\
\bottomrule
\end{tabularx}
\end{minipage}\hfill%
\begin{minipage}[t]{.395\linewidth}
\captionsetup{type=table}
\caption{\textbf{Controller upgrades and task success on PETAL.}}
\label{tab:petal-controller-versions}
\centering
\footnotesize
\setlength{\tabcolsep}{2pt}
\begin{tabular*}{\linewidth}{@{\extracolsep{\fill}}*{5}{c}@{}}
\toprule
\rule[-.95\normalbaselineskip]{0pt}{\dimexpr2\normalbaselineskip+\aboverulesep+\cmidrulewidth+\belowrulesep\relax}%
\usTableHead{Version} & \usFixedHead{Base} & \usFixedHead{Feedback} & \usFixedHead{Avoidance} & \usFixedHead{Successes} \\
\midrule
Core & \ding{51} & \ding{55} & \ding{55} & 38/100 \\
\addlinespace[.5\normalbaselineskip]
Reactive & \ding{51} & \ding{51} & \ding{55} & 42/100 \\
\addlinespace[.5\normalbaselineskip]
Guarded & \ding{51} & \ding{51} & \ding{51} & 44/100 \\
\bottomrule
\end{tabular*}
\end{minipage}
\end{table}
\endgroup

\FloatBarrier

\Needspace{6\baselineskip}
\subsection{Independent System0 Upgrades}
\label{sec:controller-versions}

To isolate System0 upgrades from policy drift (Sec.~\ref{sec:unify-fidelity-upgrades}), we replayed byte-identical 111D commands at matched timestamps from the same initial state. In each pair of trials, only the controller changed. Upstream commands remained fixed even when the robots' motions diverged.

\Needspace{19\baselineskip}
\subsubsection{Mobile Manipulation on PETAL}
\label{sec:petal-upgrade}

\begin{wrapfigure}[16]{r}{.512\linewidth}
\vspace{-\intextsep}
\centering
\includegraphics[width=\linewidth]{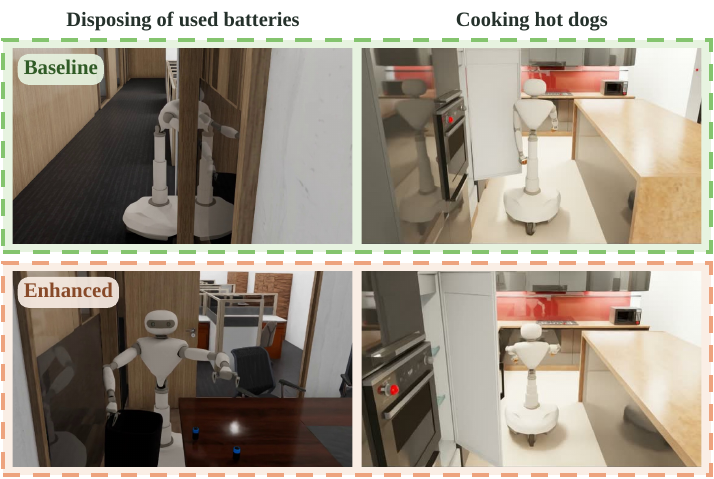}
\caption{\textbf{PETAL controller upgrades on used-battery disposal and hot-dog cooking in BEHAVIOR-1K.} The baseline (top row) and upgraded (bottom row) controllers execute identical System1 commands for each task.}
\label{fig:petal-controller-versions}
\end{wrapfigure}
On PETAL, our in-house mobile manipulator, we selected one System1 action sequence from each of 100 BEHAVIOR-1K tasks and replayed every sequence on three versions of System0. \emph{Core} mapped the protocol targets directly to base and joint commands. \emph{Reactive} used measured steering angles to coordinate base motion. \emph{Guarded} also checked for collisions involving the base, torso, and arms during trajectory planning. These successive upgrades raised task success from 38\% to 42\% and then to 44\% (Tab.~\ref{tab:petal-controller-versions}).

Two paired replays illustrate how the same commands led to different outcomes (Fig.~\ref{fig:petal-controller-versions}). During used-battery disposal, steering feedback let Reactive complete a tight turn and rejoin the reference path where Core stalled. During hot-dog cooking, collision avoidance and trajectory recovery let Guarded pass the refrigerator door and continue the task.

\Needspace{3\baselineskip}
\subsubsection{Dynamic Locomotion on Go2}
\label{sec:go2-upgrade}

We replayed eight 111D development trajectories on Go2 in the same MuJoCo scene. The base and upgraded controllers each ran every trajectory from a nominal start and two symmetric perturbations. We varied lateral position (\(\pm 1.2\,\mathrm{cm}\)), roll (\(\pm 2^\circ\)), and lateral velocity (\(\pm 0.045\,\mathrm{m/s}\)) together, reversing all three signs between perturbations. We scored all 24 paired trials on completion, tracking, collisions, sustained joint overspeed, and standing stability (Appendix~\ref{app:go2-control-upgrade}).

The upgrade doubled the pass rate from 12/24 (50\%) to 24/24 (100\%) and retained all 12 prior passes (Tab.~\ref{tab:go2-controller-versions}). All four newly successful trajectories involved jumps. For the lateral jump with a \(72^\circ\) turn from the nominal start, airborne displacement along the target direction rose from \(-1.1\) to \(12.1\,\mathrm{cm}\).

\begin{table}[!ht]
\caption{\textbf{Paired Go2 results on eight development trajectories.} Each fraction counts passes across three initial states. The last column reports observations from the nominal state. Arrows run from the base to the upgraded controller.}
\label{tab:go2-controller-versions}
\centering\footnotesize
\setlength{\tabcolsep}{2pt}
\begin{tabularx}{\columnwidth}{@{}>{\raggedright\arraybackslash}p{.28\columnwidth}cc>{\raggedright\arraybackslash}X@{}}
\toprule
\usTableHead{Motion} & \usFixedHead{Base} & \usFixedHead{Upgraded} & \usTableHead{Nominal-state observation} \\
\midrule
Crouched turn and scan & 3/3 & 3/3 & Both crouched and scanned \\
Diagonal walk with varying stride & 3/3 & 3/3 & Both moved forward and laterally \\
Alternating foot reaches & 3/3 & 3/3 & Both reached from three-foot support \\
Short diagonal jump & 3/3 & 3/3 & Airborne displacement along target direction \(19.2 \to 29.3\,\mathrm{cm}\) \\
Lateral jump with \(72^\circ\) turn & 0/3 & 3/3 & Airborne displacement along target direction \(-1.1 \to 12.1\,\mathrm{cm}\) \\
Two jumps with a change of direction & 0/3 & 3/3 & Forward distance on the second jump \(7.6 \to 23.3\,\mathrm{cm}\) \\
Diagonal jump onto one step & 0/3 & 3/3 & Sustained non-foot contact \(150 \to 0\,\mathrm{ms}\) \\
Three consecutive stair jumps & 0/3 & 3/3 & Forward speed at first takeoff \(0.50 \to 1.20\,\mathrm{m/s}\) \\
\addlinespace[2pt]
\textbf{Trials passed} & \textbf{12/24} & \textbf{24/24} & \\
\bottomrule
\end{tabularx}
\end{table}

Both controllers identify support and flight phases and simulate candidate motions in MuJoCo. The base controller converts reference displacement and yaw into push-off commands and searches locally over crouch depth, leg extension, and landing compression. The upgrade computes a target takeoff velocity from center-of-mass displacement, flight time, and gravity (Eq.~\eqref{eq:app-go2-takeoff}). It uses measured velocity to estimate the required momentum change, plans push-off, leg tucking, and landing jointly, and searches for a braking maneuver if simulation predicts a collision or excessive joint speed.

On the three-step ascent from the nominal start (Fig.~\ref{fig:go2-obstacle-tasks}(a), panel~D), the upgrade increased forward speed at the first takeoff from \(0.50\) to \(1.20\,\mathrm{m/s}\). The base controller fell short of the first step. The upgraded controller cleared all three steps and remained standing.

\FloatBarrier

\section{Conclusion and Future Plan}

Prior embodied frameworks aligned cross-robot data only in training or relied on gripper-only or morphology-bound interfaces, leaving runtime models tied to robot-specific action spaces and confounding controller upgrades with policy drift. Unified-System0 (US0) resolves this runtime gap through the extensible \emph{111D Action Interface} and embodiment-aware optimization, calibrated hand retargeting, and substep feedback. Across arms, multifingered hands, mobile manipulators, quadrupeds, and humanoids, US0 unlocks zero-shot demonstration, System1, and System2 reuse via geometric alignment alongside regression-free System0 evolution on identical commands. We will extend hardware validation of US0 to a wider range of tasks and robot morphologies, including bipedal, wheeled, and dual-arm platforms. We will also evaluate closed-loop System0 upgrades under fixed policies and starts, pair open-weight System2 models with agent harnesses, and add fingertip contact constraints for gripper-to-hand grasps.

\FloatBarrier
\bibliographystyle{plainnat}
\bibliography{unit-system0/rss/references}

\clearpage
\startcontents[appendix]
\pdfbookmark[1]{Appendix Contents}{appendix-contents}
\section*{\Large Appendix Contents}
\begin{tcolorbox}[colback=black!4,colframe=black!18,boxrule=.45pt,
  arc=2.5mm,left=5mm,right=5mm,top=1mm,bottom=1mm,
  before skip=4pt,after skip=0pt]
  \fontsize{10}{13.5}\selectfont
  \printcontents[appendix]{appendix}{1}[2]{}
\end{tcolorbox}

\appendix

\section{Encoding and Executing Actions}
\label{app:payload}

\subsection{Valid Fields and Reference Frames}

To hold a foot fixed relative to the base, we encode the identity increment \([0,0,0,0,0,0,1]\). An inactive foot slot carries the same value, and the embodiment's capability mask distinguishes the two cases. Single-arm robots use the right-arm channel by default. We exclude unobserved components and the three displacement components derived from base velocity from direct supervision. Quaternion error is the angle between the two orientations.

The base axes point forward, left, and up. Over a step of duration \(\Delta t_t\), the encoder treats the body-frame linear and angular velocities as constant. Given this twist \(\xi_t=(v_t,\omega_t)\), the commanded base pose evolves as
\begin{equation}
T^W_{B,t}=T^W_{B,t-1}\operatorname{Exp}(\widehat{\xi}_t\Delta t_t).
\end{equation}
Its translation gives the derived base displacement in Tab.~\ref{tab:payload}. For R1 Pro, we construct planar base poses from measured horizontal position and heading. Taking the \(\mathrm{SE}(2)\) logarithm of the relative transform between successive poses and dividing by the step duration gives the forward, lateral, and yaw velocities. We then express the measured head, palm, and waist poses relative to the base at each frame and difference consecutive poses as in Eq.~\eqref{eq:accumulate}. The first increment uses the measured pose just before replay. Quaternion signs are kept continuous between frames.

\subsection{Retargeting a Hand Shape}

The 22 canonical hand angles determine the vectors between fingers and from fingers to the palm. System0 matches these vectors to the corresponding keypoint pairs on the target hand. For pair \(r\), the calibration \((A_{e,r},b_{e,r})\) maps the canonical vector into the target hand's frame and scale. The solver chooses feasible actuated joint angles \(q^h\in\mathcal Q_e^h\) by minimizing the weighted vector errors and a penalty on changes between steps.

\begin{equation}
\begin{aligned}
q_t^{h,*}\in\arg\min_{q^h\in\mathcal Q^h_e}\;&
 \sum_{r\in\mathcal V_e} w_r\,\rho\!\left(V_r^e(q^h)
       -\widehat V_r^e(h_t)\right)\\
 &+\lambda_h\,\mathcal R(q^h,q_{t-1}^{h}),\\
\widehat V_r^e(h_t)={}& A_{e,r}V_r^{\mathrm{std}}(h_t)+b_{e,r}.
\end{aligned}
\label{eq:app-hand}
\end{equation}

Here \(V_r^e(q^h)\) is the vector produced by the target hand, \(\rho\) measures its mismatch with the calibrated vector, and \(\lambda_h\) controls temporal smoothing. The optimizer enforces the target hand's joint couplings from its URDF model~\cite{dex-retargeting}.

\Needspace{4\baselineskip}
\section{Experimental Settings and Supplementary Results}
\label{app:experiment}

\subsection{Teleoperation Replay}

\begin{figure}[!ht]
\centering
\includegraphics[width=.85\linewidth]{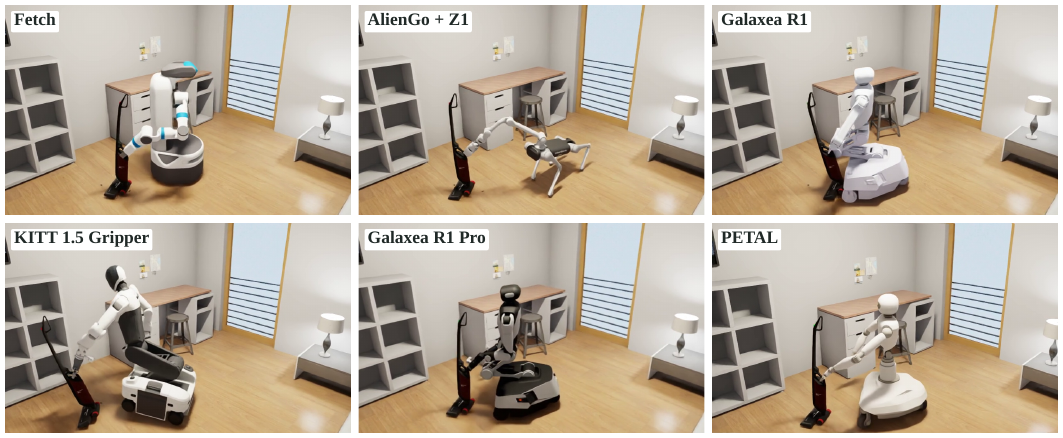}
\caption{\textbf{Grasping a vacuum in BEHAVIOR-1K task 069.} R1 Pro supplied the demonstration. Fetch, AlienGo + Z1, Galaxea R1, and Kitt15 subsequently carried and released the vacuum.}
\label{fig:teleoperation-vacuum-grasp}
\end{figure}

\begin{figure}[!ht]
\centering
\includegraphics[width=.85\linewidth]{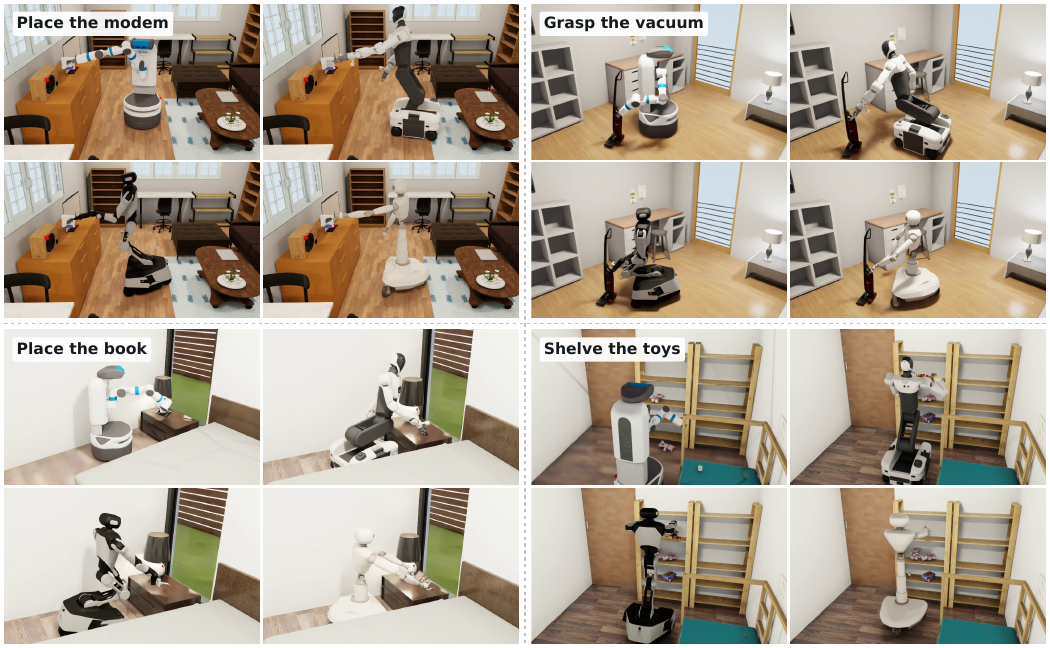}
\caption{\textbf{Teleoperation replay on four robots per task.} The panels show modem placement, vacuum grasping, book placement, and shelving toys.}
\label{fig:teleoperation-task-examples}
\end{figure}

The vacuum replay in Fig.~\ref{fig:teleoperation-vacuum-grasp} shows six robots grasping the same vacuum cleaner. Fig.~\ref{fig:teleoperation-task-examples} shows where each of four robots stops its base and how it positions its arm as it approaches the same object.

\FloatBarrier
\Needspace{12\baselineskip}
\subsection{Whole-Body Motion Replay}
\label{app:motion-control}

Joint-space targets depend on a robot's kinematics~\cite{ji2026exbody2,xie2025kungfubot}. Native and protocol replays of joint trajectories from policies or scripts used the same initial state, physics, and control period. We clipped the reference angles to joint limits and bounded the change per joint in one step by \(0.99\,\dot q_{\max}\Delta t_t\). Native replay sent the clipped angles directly. For protocol replay, we used forward kinematics to convert the same clipped angles into hand and foot pose increments and trunk velocities. System0 solved for joint commands as the robot changed support.

\begin{figure}[!htb]
\centering
\includegraphics[width=.89\linewidth]{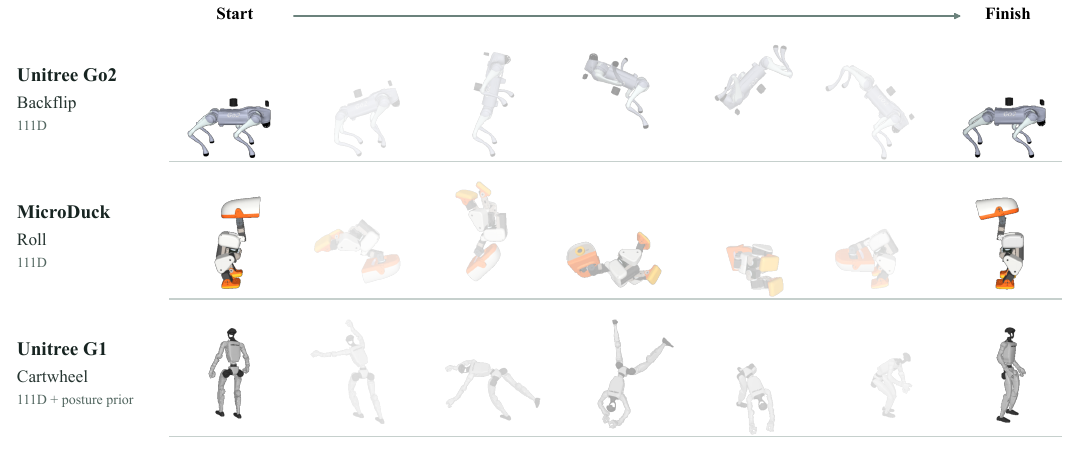}
\caption{\textbf{Dynamic whole-body motion through the 111D Action Interface.} The rows show the Unitree Go2 backflip, MicroDuck roll, and Unitree G1 cartwheel from top to bottom.}
\label{fig:motion111-ghosts}
\end{figure}

Fig.~\ref{fig:motion111-ghosts} shows one free-base trial per robot. Go2 accumulated \(368.2^\circ\) of absolute pitch rotation in its backflip and landed on all four feet. MicroDuck regained support after its roll. Both used only the 111-dimensional protocol commands.

For the G1 cartwheel, we also supplied the clipped 29-joint reference as the posture prior \(q_{\mathrm{nom}}\) in Eq.~\eqref{eq:ik}, with \(\lambda=10^{-5}\). We initialized the solve at that reference, clipped to the current feasible interval. The protocol-only control used the same action packets and completion criteria with \(\lambda=0\). With the prior, G1 supported itself on its hands for \(0.335\,\mathrm{s}\) while inverted and stood upright for \(0.96\,\mathrm{s}\) after landing.

\FloatBarrier
\captionsetup[table]{skip=5pt}
\setlength{\intextsep}{10pt plus 2pt minus 2pt}
\setlength{\textfloatsep}{12pt plus 2pt minus 2pt}
\subsection{Training and Evaluation Details on Simulated Benchmarks}
\label{app:system1-transfer}

\textbf{Source baselines and training-free transfer.} We trained one A2WLA policy per benchmark as the System1 source baseline. Tab.~\ref{tab:system1-source-training} gives the training settings for ALOHA-AgileX (Tab.~\ref{tab:system1-robotwin}) and R1 Pro (Tab.~\ref{tab:system1-behavior}). For zero-shot transfer, we froze the policy weights and normalization statistics. Each target robot used the source policy without additional training or target-robot demonstrations.

\textbf{Shared training setup.} We jointly trained the vision--language backbone and action expert on eight NVIDIA A800 GPUs (80\,GB each) using distributed data parallelism. The learning rate rose linearly and then decayed on a cosine schedule. Given three \(224\times224\) camera views and the robot's proprioceptive state, A2WLA directly predicted a \(50\times111\) action chunk. Each row specifies one control step in the 111D Action Interface of Unified-System0 (Tab.~\ref{tab:payload}).

\begin{table}[!t]
\centering
\captionsetup{justification=centering}
\caption{\textbf{Training configurations for the A2WLA source baselines in Tabs.~\ref{tab:system1-robotwin} and~\ref{tab:system1-behavior}.}}
\label{tab:system1-source-training}
\footnotesize
\setlength{\tabcolsep}{1.2em}
\renewcommand{\arraystretch}{1.03}
\begin{tabular}{lcc}
\toprule
\usTableHead{Configuration} & \textbf{\usFixedHead{RoboTwin 2.0}} & \textbf{\usFixedHead{BEHAVIOR-1K}} \\
\midrule
Source robot & ALOHA-AgileX & R1 Pro \\
Number of GPUs & 8 & 8 \\
Precision & bf16 & bf16 \\
Optimizer & Muon + AdamW & Muon + AdamW \\
Global batch size & 256 & 256 \\
Peak learning rate & \(7.5\times10^{-5}\) & \(7.5\times10^{-5}\) \\
Final learning rate & \(2.5\times10^{-6}\) & \(2.5\times10^{-6}\) \\
Learning rate schedule & Cosine decay & Cosine decay \\
Weight decay & \(1\times10^{-3}\) & \(1\times10^{-3}\) \\
Warmup steps & 500 & 1,000 \\
Gradient clipping & 1.0 & 1.0 \\
Training steps & 60,000 & 80,000 \\
\midrule
Action chunk size \(H\) & 50 & 50 \\
Canonical action dimension & 111 & 111 \\
Short-term memory frames & 2 & 2 \\
Temporal gap (frames) & 15--60 & 15--60 \\
Mean flow samples \(\bar{N}\) & 4 & 4 \\
Embodiment dropout & 0.15 & 0.15 \\
VLM backbone & Trainable & Trainable \\
Action expert & Trainable & Trainable \\
\bottomrule
\end{tabular}
\end{table}

\Needspace{4\baselineskip}
\textbf{RoboTwin 2.0 (Tab.~\ref{tab:system1-robotwin}).} We trained the ALOHA-AgileX baseline for 60,000 steps (about 18 hours) on 27,500 demonstrations across 50 tasks in the Clean and Random settings. On ARX-X5, Franka Panda, and UR5-WSG, we varied three alignments relative to ALOHA-AgileX. To align the base, we moved the arm as a unit with its joints fixed. To match the source tool pose, we adjusted the initial joints with the base fixed. We aligned the wrist camera relative to the end effector while holding the arm still. Tab.~\ref{tab:system1-robotwin-aggregate} gives equal weight to both settings and all three target arms.

\begin{table}[!htbp]
\caption{\textbf{RoboTwin success rates (\%) across 50 tasks.} Overall rates weight the three target arms and both environments equally. The source robot is shown separately.}
\label{tab:system1-robotwin-aggregate}
\centering\footnotesize
\setlength{\tabcolsep}{1.35em}
\begin{tabular}{lccc}
\toprule
\usTableHead{Evaluation condition} & \usFixedHead{Clean} & \usFixedHead{Random} & \usFixedHead{Overall} \\
\midrule
Source (ALOHA-AgileX) & 75.58 & 76.16 & 75.87 \\
\midrule
Base, end effector, and camera & 57.19 & 58.66 & 57.92 \\
End effector and camera only & 43.70 & 46.45 & 45.08 \\
End effector only & 40.31 & 40.32 & 40.32 \\
All disabled & 17.93 & 17.73 & 17.83 \\
\bottomrule
\end{tabular}
\end{table}

\textbf{BEHAVIOR-1K (Tab.~\ref{tab:system1-behavior}).} Starting from pretrained weights, we trained the R1 Pro baseline for 80,000 steps (about 24 hours) on 2,000 demonstrations across ten tasks. Overall completion pools 50 trials per robot and setting. R1 Pro completed 5 of 10 grasps, 23 of 30 lifts, and 9 of 10 door openings (37/50 overall, 74\%).

On R1, PETAL, and Kitt15, we aligned wrist-camera poses and head-camera orientations, retaining each head camera's mounting height to avoid occlusion. Both \emph{Base} and \emph{Base + R1 Pro skin} used the frozen R1 Pro policy. Only the rendered appearance changed between the two settings.

\textbf{Mixed training control.} The \emph{Mixed training} rows in Tab.~\ref{tab:system1-behavior} are separate from zero-shot transfer. We continued training the R1 Pro policy on a \(9{:}1\) mix of source and target data, including 62 demonstrations from R1, 26 from Kitt15, and 44 from PETAL. We evaluated it with each robot's native appearance.

\FloatBarrier
\Needspace{4\baselineskip}
\subsection{System2 Decisions and Task Outcomes}
\label{app:system2-evaluation}

GPT (Astra 6.2, high) and Qwen3.8-27B-INT4 each ran ten tasks on four robots, using public instance 301 and seed 0 for each task (40 episodes per agent). At each decision, the agent saw RGB-D images, robot state, available skills, task progress \(Q\), and the remaining budget. It could read the last four decisions and a summary of earlier feedback. All four robots used the same goals and completion criteria, extracted from the task instructions and successful demonstrations.

A skill call, an observation request, and a pixel inspection each used one decision. For a contact skill, the executor used the selected pixel and depth to locate the target in the robot's base frame. It returned fresh images and measured state when the skill finished. Episodes ended on success, environment termination, or the 100th decision.

\begin{figure}[!t]
\centering
\includegraphics[width=.90\linewidth]{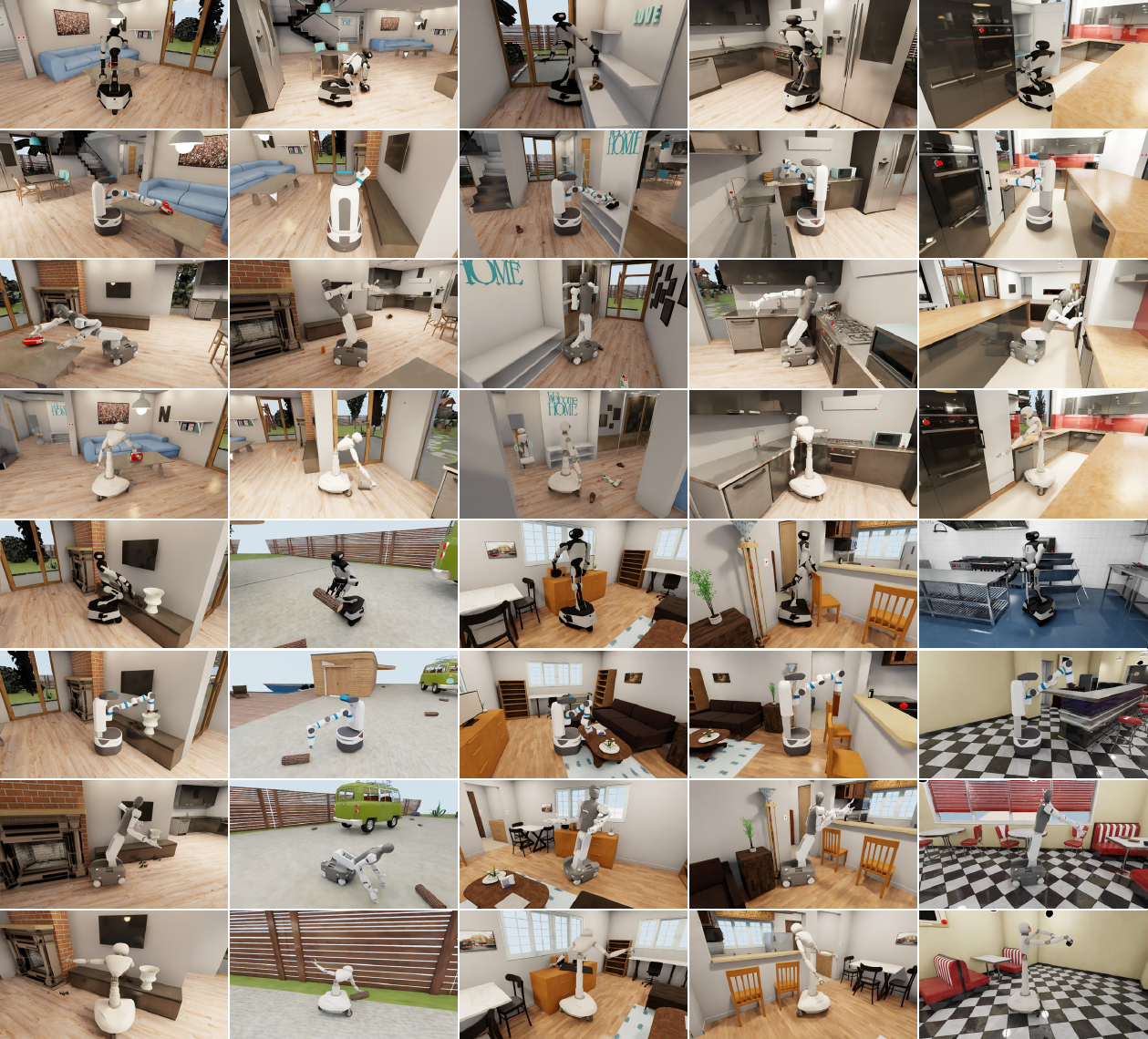}
\caption{\textbf{GPT on ten BEHAVIOR-1K tasks.} Each block shows five tasks in the order of Tab.~\ref{tab:system2-task-progress}. Rows show R1 Pro, Fetch, Kitt15, and PETAL from top to bottom.}
\label{fig:system2-astra-frames}
\end{figure}

GPT on PETAL turned on the radio within ten decisions, the only success that early across both agents. Tab.~\ref{tab:system2-task-progress} reports the final scores, and Fig.~\ref{fig:system2-astra-frames} shows GPT on all ten tasks. Qwen spent 1,568 of 3,925 decisions (39.9\%) on extra observations or pixel inspection, compared with 11 of 3,598 (0.3\%) for GPT (Tab.~\ref{tab:system2-decision-mix}).

\begingroup
\setlength{\intextsep}{14pt plus 2pt minus 2pt}
\begin{table}[!htbp]
\caption{\textbf{Terminal task progress \(Q\), shown as GPT/Qwen.} A score of 1 denotes official success.}
\label{tab:system2-task-progress}
\centering
\small
\renewcommand{\arraystretch}{1.21}
\setlength{\tabcolsep}{1.2em}
\begin{tabular}{llcccc}
\toprule
\usTableHead{ID} & \usTableHead{Task} & \usFixedHead{R1 Pro} & \usFixedHead{Fetch} & \usFixedHead{Kitt15} & \usFixedHead{PETAL} \\
\midrule
000 & Turn on the radio & 1/1 & 0/0 & 1/0 & 1/0 \\
001 & Pick up trash & 0.33/0 & 0.67/0 & 0/0 & 0/0 \\
022 & Put shoes on a rack & 0.50/0 & 0.20/0 & 0/0 & 0.20/0 \\
040 & Microwave popcorn & 1/0 & 0/0 & 0/0 & 0/0 \\
045 & Cook hot dogs & 0/0 & 0/0 & 0/0 & 0/0 \\
056 & Make rose centerpieces & 0/0 & 0/0 & 0/0 & 0/0 \\
058 & Stack wood & 0.33/0 & 0/0 & 0/0 & 0/0 \\
077 & Install a modem & 0.50/0 & 0/0 & 0/0 & 0.50/0 \\
083 & Store honey & 0/0 & 0/0 & 0/0 & 0/0 \\
085 & Put dirty dishes in the sink & 0.50/0 & 0/0 & 0/0 & 0/0 \\
\bottomrule
\end{tabular}
\end{table}

\begin{table}[!htbp]
\caption{\textbf{Decisions per agent across ten episodes on each robot.} The last four columns give percentages of decisions. Other actions include torso and gripper commands and waiting.}
\label{tab:system2-decision-mix}
\centering
\small
\renewcommand{\arraystretch}{1.21}
\setlength{\tabcolsep}{1.2em}
\begin{tabular}{llccccc}
\toprule
\usTableHead{Robot} & \usFixedHead[l]{Agent} & \usFixedHead{Decisions} & \usFixedHead{Base} & \usFixedHead{Observe} & \usFixedHead{Inspect} & \usFixedHead{Other} \\
\midrule
R1 Pro & GPT & 895 & 16.9 & 0.0 & 0.4 & 82.7 \\
 & Qwen & 944 & 35.9 & 32.1 & 14.1 & 17.9 \\
\addlinespace[4pt]
Fetch & GPT & 920 & 34.0 & 0.0 & 0.1 & 65.9 \\
 & Qwen & 981 & 57.9 & 23.9 & 9.3 & 9.0 \\
\addlinespace[4pt]
Kitt15 & GPT & 905 & 28.6 & 0.0 & 0.2 & 71.2 \\
 & Qwen & 1,000 & 44.8 & 25.6 & 14.8 & 14.8 \\
\addlinespace[4pt]
PETAL & GPT & 878 & 18.3 & 0.0 & 0.5 & 81.2 \\
 & Qwen & 1,000 & 44.9 & 30.9 & 9.4 & 14.8 \\
\bottomrule
\end{tabular}
\end{table}
\endgroup

\FloatBarrier
\Needspace{4\baselineskip}
\subsection{Go2 Takeoff and Landing}
\label{app:go2-control-upgrade}

Both Go2 controllers replayed the same eight trajectories in the same MuJoCo scene. Each trajectory used one nominal start and two paired perturbations. In one perturbation, we added \(1.2\,\mathrm{cm}\) of lateral displacement, \(2^\circ\) of roll, and \(0.045\,\mathrm{m/s}\) of lateral velocity. In the other, we reversed all three offsets. Both controllers were scored on completion, tracking, collisions, sustained joint overspeed, and standing stability in the final second (Tab.~\ref{tab:go2-controller-versions}).

Given a planned flight time \(T_f\), the upgraded controller uses gravity \(\mathbf g\) and the displacement from the estimated takeoff center of mass \(\hat{\mathbf c}_{\mathrm{off}}\) to its landing target \(\mathbf c_{\mathrm{land}}^*\) to set the takeoff velocity,

\begin{equation}
\mathbf v_{\mathrm{off}}^*
 = \frac{\mathbf c_{\mathrm{land}}^*-\hat{\mathbf c}_{\mathrm{off}}}{T_f}
   -\tfrac{1}{2}\mathbf g T_f .
\label{eq:app-go2-takeoff}
\end{equation}

On the first jump of the three-step ascent from the nominal start, Go2 reached \(1.20\,\mathrm{m/s}\) against a target forward speed of \(1.11\,\mathrm{m/s}\). Flight lasted \(0.35\,\mathrm{s}\) against a planned \(0.44\,\mathrm{s}\).

\FloatBarrier

\end{document}